\PassOptionsToPackage{nopatch=eqnum}{microtype}
\documentclass[11pt]{scaleai-paper}
\usepackage{amsmath,amsfonts,amssymb,booktabs,array,tabularx}
\usepackage[square,numbers,sort&compress]{natbib}
\usepackage{xspace,upquote}
\usepackage[colorlinks=true,linkcolor=scaleLink,citecolor=scaleLink,urlcolor=scaleLink]{hyperref}
\usepackage[capitalise,nameinlink]{cleveref}
\usepackage[section]{placeins}
\usepackage{fontawesome5}
\usepackage{needspace}
\newcommand{\paperTitle}{Tangram Arena: Evaluating Constrained Visual Design via an Ancient Chinese Children's Puzzle}
\hypersetup{pdftitle={\paperTitle},
  pdfauthor={Renxiong Wang, Jingxuan Fan, Xingang Guo, Minglai Yang, Yuan (Emily) Xue, Tong Zhao}}

\usepackage{amsmath,amsfonts,bm}

\def\eqref#1{equation~\ref{#1}}

\def\1{\bm{1}}

\DeclareMathAlphabet{\mathsfit}{\encodingdefault}{\sfdefault}{m}{sl}
\SetMathAlphabet{\mathsfit}{bold}{\encodingdefault}{\sfdefault}{bx}{n}

\newcommand{\bench}{Tangram Arena\xspace}

\newcolumntype{Y}{>{\raggedright\arraybackslash}X}

\title{\huge\paperTitle}
\author{Renxiong Wang}
\author{Jingxuan Fan}
\author{Xingang Guo}
\author{Minglai Yang}
\author{Yuan (Emily) Xue}
\author{Tong Zhao}
\affil{Scale AI}
\contact{\href{https://tangram-arena.vercel.app}{\faGlobe\,Website}\qquad\href{https://github.com/renxiongscale/tangram-arena}{\faGithub\,GitHub}\qquad\href{https://huggingface.co/datasets/ScaleAI/tangram-arena}{\raisebox{-0.15em}{\includegraphics[height=1.0em]{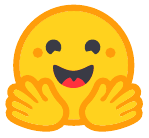}}\,Hugging Face}\\[2pt]Correspondence: \href{mailto:renxiong.wang@scale.com}{renxiong.wang@scale.com}}

\begin{document}
\widowpenalty=10000
\clubpenalty=10000
\maketitle
\begin{abstract}
AI agents can now generate web pages, illustrations, and videos through code, yet it remains unclear how well they design under tight geometric and representational constraints. We introduce \bench, a benchmark based on the tangram, a traditional Chinese puzzle. Given only a subject such as ``giraffe wearing a top hat'' with no target outline, an agent must arrange seven fixed pieces into a single connected, non-overlapping figure. A geometric verifier checks rule compliance, while vision models separately evaluate silhouette recognisability and overall design quality. Evaluating 12 agents across 300 subjects reveals four main findings. First, satisfying geometric rules and conveying the subject are distinct abilities: Muse Wonder submitted 281 legal layouts compared to Gemini 4 Neon's 176, yet received only 10.1\% of recognition votes versus Neon's 51.0\%. Second, agents perform substantially better on classic subjects with published solutions (mean design score 4.70) than on everyday, fantastical, and pop-culture subjects without them (3.30--3.61). Third, design quality tracks visual inspection more closely than search breadth, correlating more strongly with how often an agent views its own renders (Spearman $\rho=0.71$) than with how many layouts it explores ($\rho=0.49$). Fourth, each agent follows a consistent workflow: a classifier trained solely on execution traces identifies the agent with 88.9\% balanced accuracy on unseen concept groups. Overall, GPT-6.3 Astra leads on both recognisability and design quality, and model judges closely match human raters in ranking the agents ($\rho=0.95$ on 50 subjects).
\end{abstract}
\section{Introduction}\label{sec:intro}

When an agent writes front-end code to reproduce a screenshot, evaluation is straightforward: the rendered page can be compared directly against the target \citep{si2024design2code,xiao2025designbench}. Open-ended visual design tasks lack such a single reference. Whether generating an educational animation in Code2Video \citep{chen2025code2video,chen2026code2videocompass}, an SVG illustration \citep{chen2025svgenius,rodriguez2026vectorgym}, or a CAD model from text \citep{khan2024text2cad,wang2026text2cad}, the agent must decide what the output should look like, knowing that many distinct designs can fulfil the same prompt.

One way to evaluate open-ended visual design is through another model's perception. Vision models already interpret abstract drawings \citep{nie2020bongard}, infer what a player intended to build out of blocks \citep{zhu2025guessbench}, and rate the quality of generated videos and vector graphics \citep{chen2026code2videocompass,rodriguez2026vectorgym}. A designer faces the inverse problem: choosing visual cues that allow a viewer to recover the intended subject. We study this problem under tight geometric and representational constraints, where the agent is restricted to a small, fixed set of shapes and must use every piece.

Our benchmark, \bench, is built on the tangram, a traditional Chinese puzzle formed by dissecting a square into seven pieces: two large triangles, one medium triangle, two small triangles, a square, and a parallelogram. Whereas the standard puzzle provides a target outline to fill, we give the agent only a subject name and a short description, requiring it to invent the silhouette itself.

\begin{figure}[t]
\centering
\includegraphics[width=\linewidth]{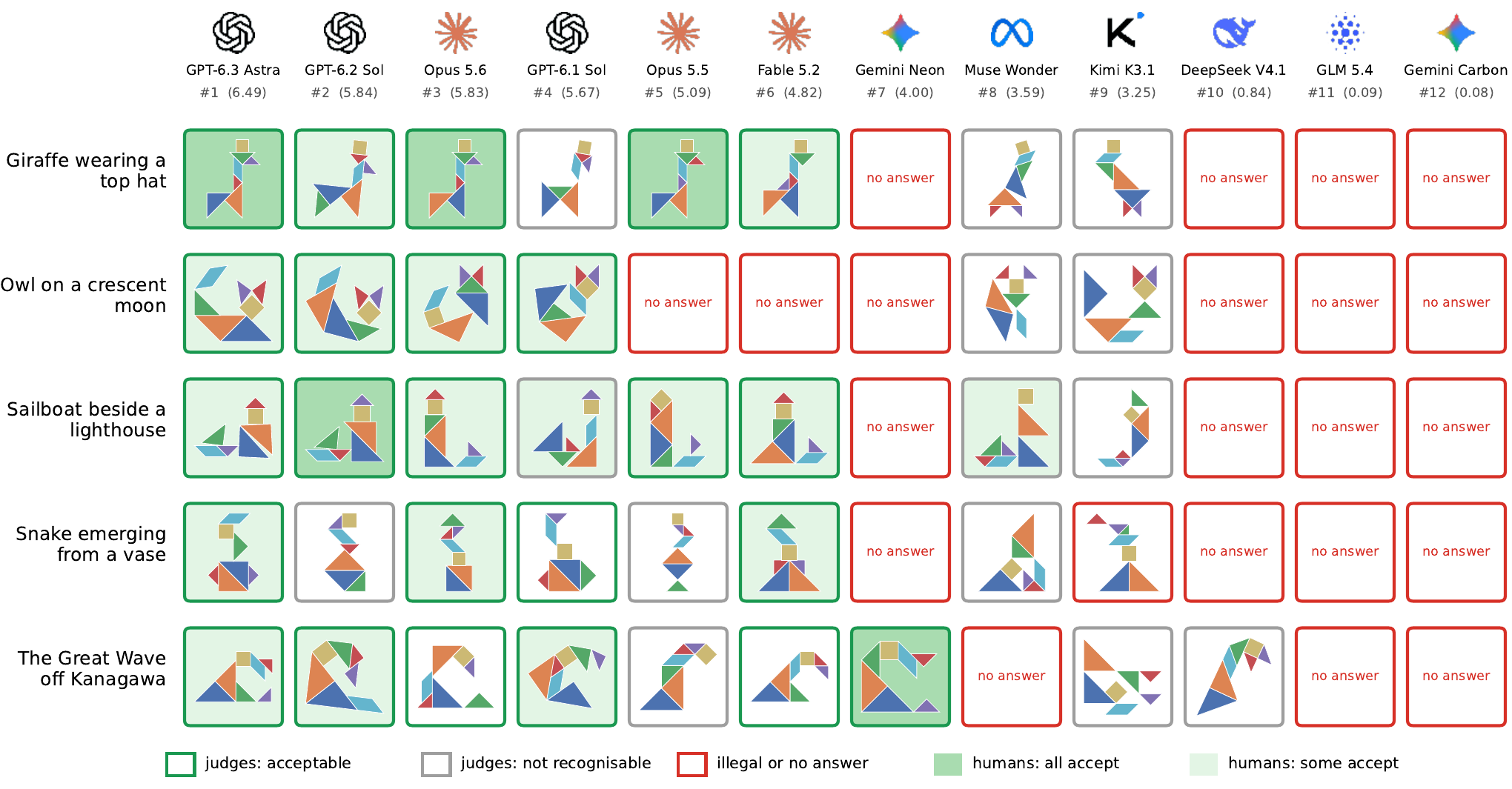}
\caption{\textbf{Representative designs across 12 agents on five subjects without published solutions.} Every cell uses the same seven tangram pieces; pieces are coloured here for clarity, whereas judges saw solid black silhouettes. Green frames indicate a majority of the six recognition votes, grey frames other legal designs, and red frames missing or illegal submissions. Dark green shading indicates that all human raters accepted the design, and light green that some did. Columns are ordered by mean design score over all 300 tasks, with Sol 6.2 and Opus 5.6 treated as tied (\Cref{sec:leaderboard}).}
\label{fig:overview}
\end{figure}

Consider the first row of \Cref{fig:overview}: \emph{giraffe wearing a top hat}. Using the square for the hat immediately constrains the rest of the figure: a triangle beneath it can suggest both a brim and a muzzle, leaving the parallelogram for the neck. Pieces may be rotated or flipped, but they cannot be scaled, overlapped, or left disconnected. Because judges view only a solid black silhouette, any detail that relies on internal seams between pieces disappears. The agent must therefore plan the overall silhouette, assemble it legally, and allocate its limited pieces to the most informative features.

\begin{figure}[t]
\centering
\includegraphics[width=\linewidth]{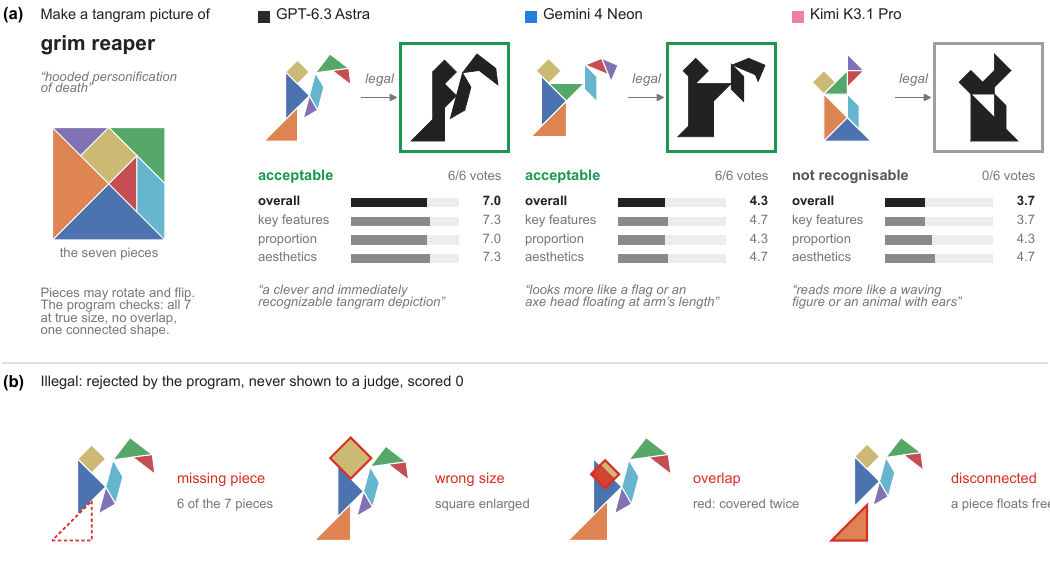}
\caption{\textbf{Evaluation pipeline illustrated on \emph{grim reaper}.} (a) Three legal submissions: the first two each earned $6/6$ recognition votes but scored 7.0 and 4.3 for design quality, while the third earned no votes. Bars show mean ratings out of 10 (with feature ratings rescaled), and quotations come from individual judges. (b) Any missing, resized, overlapping, or disconnected piece disqualifies a layout prior to judging.}
\label{fig:rules}
\end{figure}

We evaluated 12 agents on 300 subjects, giving each agent 30 minutes per subject to write code, render drafts, and revise its layout. A programmatic verifier checks every submission against the geometric rules. For each legal layout, vision models are shown the anonymous black silhouette alongside the intended subject; they first vote on whether a viewer could recognise it without being told, and then separately rate its design quality (\Cref{fig:rules}). We define \emph{acceptance} as the share of yes votes and \emph{design score} as the mean overall rating, with illegal or missing submissions scoring zero on both metrics.

Across the 12 agents, four main findings emerge:

\textbf{Geometric compliance and visual communication are distinct abilities.} Several agents reliably satisfied the geometric rules yet rarely produced recognisable figures. Among legal designs for subjects without known solutions, acceptance ranged from 8\% to 84\% across the ten agents with enough submissions to compare. Muse Wonder submitted 281 legal layouts compared to Gemini 4 Neon's 176, yet Neon achieved 51.0\% acceptance overall versus Muse's 10.1\%. GPT-6.3 Astra excelled at both, submitting 299 legal layouts and leading on acceptance (83.1\%) and design score (6.49).

\textbf{Agents perform substantially better on familiar subjects with published solutions.} All ten comparable agents achieved higher acceptance on legal designs for classic subjects with known solutions than on newer subjects. Across all 12 agents, mean design scores dropped from 4.70 on classics to 3.61 on everyday subjects, 3.30 on fantastical subjects, and 3.31 on pop-culture subjects. Although some agents reproduced published outlines almost verbatim, familiar subjects may also be inherently easier to depict; the gap therefore bounds rather than isolates the role of memorisation.

\textbf{Visual self-checking tracks quality more closely than search breadth.} Across agents, mean design score correlated more strongly with the number of rendered images viewed per trial (Spearman $\rho=0.71$) than with the estimated median number of candidate layouts generated ($\rho=0.49$). Agents that rendered drafts, inspected them, and iterated outperformed those that enumerated large numbers of layouts without visual feedback.

\textbf{Each agent follows a consistent, identifiable workflow.} Even when different agents converged on similar silhouettes, their underlying processes differed markedly and remained stable across tasks. A classifier trained solely on execution traces identified the agent with 88.9\% balanced accuracy on concept groups held out from training.

Finally, we conducted a human validation study with five raters assessing recognisability on 50 tasks. Although humans and vision models sometimes disagreed on individual silhouettes, they ranked the agents similarly by acceptance (Spearman $\rho=0.95$). The human study did not evaluate design quality. We release all 300 concepts, the geometric verifier, and the judging prompts.
\section{Related Work}\label{sec:related}

\paragraph{Tangram and spatial reasoning benchmarks.}
Tangrams have been used to evaluate spatial reasoning even when the target shape is given in advance. STARE asks models to simulate sequences of spatial transformations \citep{li2025unfolding}, TangramPuzzle separates geometric validity from fidelity to a target outline \citep{liu2026tangrampuzzle}, and TangramSR uses geometric feedback to refine an assembly \citep{zong2026tangramsr}. In our setting, an agent can offload local geometric checks—such as detecting piece overlap, which remains difficult for vision models alone \citep{rahmanzadehgervi2024vision}—to the verifier. The verifier, however, cannot judge whether the resulting silhouette actually depicts the intended subject.

The closest prior work is open-ended design in Tangram-DGU \citep{li2026tangram}, which similarly starts from a concept name drawn from the 4,977 human-labelled tangrams in KiloGram \citep{ji2022abstract}. The two benchmarks diverge once a legal layout is found (\Cref{tab:prior_work}): Tangram-DGU terminates immediately and measures similarity to reference human silhouettes, whereas \bench allows continued visual revision and uses reference-free judging. Removing the dependence on human references makes it possible to evaluate subjects for which no prior tangram design exists.

\begin{table}[!htbp]
\centering
\caption{\textbf{Comparison of tangram and open-ended visual design benchmarks.} Tasks differ in what the agent may revise and how success is measured. A gloss is a short description of the concept, and IoU measures the area shared by two silhouettes relative to their union.}
\label{tab:prior_work}
\small
\setlength{\tabcolsep}{5pt}
\renewcommand{\arraystretch}{1.15}
\begin{tabularx}{\linewidth}{@{}lYYY@{}}
\toprule
Benchmark & Agent's task & Revision / stopping rule & Evaluation \\
\midrule
TangramPuzzle \citep{liu2026tangrampuzzle} & Copy a given configuration & No visual revision & Legality and outline fidelity \\
TangramSR \citep{zong2026tangramsr} & Reconstruct a silhouette & Inspect and refine the layout & IoU with the target silhouette \\
\midrule
Tangram-DGU \citep{li2026tangram} & Design a tangram for a KiloGram label & Stop once legal (at most 4~turns or 16~edits) & Legality and similarity to human silhouettes \\
PainterBench \citep{hettige2026painterbench} & Extend a shape fragment into a drawing & Inspect the canvas each turn and decide when to stop & Originality of the drawing \\
\textbf{\bench} & Design a tangram from a name and gloss & Render and revise for up to 30 minutes & Legality, then recognisability and design quality \\
\bottomrule
\end{tabularx}
\end{table}

\paragraph{Constrained visual generation.}
Recent code- and stroke-based generation methods give agents considerable freedom over geometry: SketchAgent adds strokes sequentially \citep{vinker2024sketchagent}, Chat2SVG refines the contours of simple shapes \citep{wu2024chat2svg}, and symbolic graphics programming checks whether code renders before scoring text-image alignment \citep{chen2025symbolic}. Tangrams impose a stricter physical constraint on the rendered output itself. Because the piece inventory is fixed, lengthening a giraffe's neck requires reallocating a piece from elsewhere in the figure, and even a well-placed hat is invalid if it floats disconnected above the head.

\paragraph{Evaluating recognisability and design quality.}
PainterBench fixes an initial shape fragment while letting the agent choose the subject, collecting separate ratings for creativity and recognisability \citep{hettige2026painterbench}. In contrast, we fix both the subject and the pieces, evaluating recognisability and design quality without rewarding novelty—a strong rendition of a familiar tangram can receive full credit.

Evaluations of visual recognition also vary in protocol. GuessBench asks a model to infer what a Minecraft player built from images and hints \citep{zhu2025guessbench}, whereas our judges are given the intended subject and asked to predict whether an uninformed viewer would recognise it. Following VectorGym's evaluation of generated graphics \citep{rodriguez2026vectorgym}, we validate model judgements against human raters, explicitly distinguishing item-level agreement on individual silhouettes from agent-level agreement on overall rankings (\Cref{sec:validity}).
\Needspace{8\baselineskip}
\section{Task Design and Setup}\label{sec:benchmark}

\subsection{Subjects With and Without Published Solutions}\label{sec:concept_bank}

To distinguish tasks where agents may rely on existing solutions from those requiring novel silhouette design, we compiled a bank of 663 concepts organised into four groups. For \texttt{classic}, we selected subjects from published human tangram collections. For the remaining three groups, we selected subjects for which we found no solution in the sources we screened. This distinction reflects the documented availability of a reference solution rather than whether a subject appeared in a model's training data.

The three non-classic groups test different aspects of visual abstraction. Everyday objects such as a \emph{stethoscope} (\texttt{uncharted}) have familiar forms but few straight edges. Mythic figures and invented scenes such as a \emph{giraffe wearing a top hat} (\texttt{fantastical}) require combining multiple visual cues into a single coherent silhouette. Artworks, emoji, folklore, and landmarks such as \emph{Mount Fuji} (\texttt{popculture}) ask the agent to evoke a specific, widely recognised image.

Before running any agent, we fixed group quotas and drew a stratified sample by source using a fixed random seed (\Cref{app:bank}). All agents were evaluated on the resulting 300 tasks, which we refer to as the \emph{core}: 80 \texttt{classic}, 120 \texttt{uncharted}, 50 \texttt{fantastical}, and 50 \texttt{popculture}.

\subsection{Task Specification and Environment}\label{sec:task_rules}\label{sec:environment}

Each task prompt provides a subject name, a short description—for example, \emph{carrot} asks for ``a long, pointed carrot with a broad shoulder and a spray of leaves''—and the vertex coordinates of the starting $4\times4$ square (\Cref{app:prompts}). The agent defines a new layout by outputting the vertex coordinates of all seven pieces. Using code, it may test candidate positions, rotate pieces by any angle, or reflect them, and it can render layouts either in colour to inspect individual pieces or as solid black silhouettes to preview what judges will see. The prompt specifies an upright orientation with the $y$-axis pointing up; an inverted figure can still pass geometric verification, but silhouettes are shown to judges exactly as submitted without reorientation.

Note that the scoring description given to agents differed from the evaluation protocol we actually ran. Agents were told that illegal submissions would score zero and that vision models would select the depicted subject from a list of options, with the goal of maximising the fraction choosing the target (no distractor list was provided). During evaluation, however, judges instead cast yes/no votes on recognisability and rated design quality using a rubric that was withheld from the agents (\Cref{sec:metrics}).

\subsection{Geometric Verification}

Agents can validate drafts using the same programmatic verifier that grades final submissions. The verifier checks that all seven pieces appear exactly once at their original size and shape, that no two pieces overlap, and that all pieces form a single connected figure, where vertex-to-vertex contact suffices. To accommodate floating-point imprecision, we use a tolerance of $\epsilon=0.005$ in coordinate units where the starting square has area 16.

For piece identifier $i$, let $P_i$ denote the submitted polygon and $Q_i$ the canonical piece, with vertices $p_{ik}$ and $q_{ik}$. We measure the maximum vertex discrepancy under the optimal rigid alignment:
\[
  e_i=\min_{T,\pi}\max_k\|T(p_{ik})-q_{i,\pi(k)}\|_2,
\]
where $T$ allows translation, rotation, and optional reflection, but not scaling, and $\pi$ allows either vertex traversal direction and any starting vertex. Any polygon with an incorrect vertex count fails immediately.

We test overlap by width rather than area. Let $w(R)$ denote the minimum distance between parallel supporting lines enclosing a region $R$, with $w(R)=0$ when $R$ is empty, a point, or a line segment. In the contact graph $G$, pieces $i$ and $j$ are connected by an edge if the minimum distance between their boundaries is at most $\epsilon$. A submission is legal if and only if each of the seven piece identifiers appears exactly once and
\[
  \max_i e_i\le\epsilon,\qquad
  \max_{i<j} w(P_i\cap P_j)<\epsilon,\qquad
  G\text{ is connected}.
\]
Thus, a chain of vertex contacts is sufficient for connectivity, whereas any overlapping sliver disqualifies the layout once its minimum width reaches $\epsilon$.

\subsection{Agents and Trials}

Each \emph{agent} pairs a language model with a software harness used to execute code, inspect rendered images, and write files (\Cref{tab:harnesses}). We use short names in the text and full model names in the figures; because each model was evaluated with a single fixed harness, both refer to the same model--harness pair.

\begin{table}[!htbp]
\centering
\caption{\textbf{Model--harness pairings evaluated in \bench.} Short names follow the order of models within each row. OpenHands spans the last two rows.}
\label{tab:harnesses}
\small
\begin{tabular*}{\linewidth}{@{\extracolsep{\fill}}lll@{}}
\toprule
Harness & Models & Agent short names \\
\midrule
Codex CLI & GPT-6.3 Astra, GPT-6.2 Sol, GPT-6.1 Sol & Astra, Sol 6.2, Sol 6.1 \\
Claude Code & Claude Opus 5.6, Claude Fable 5.2, Claude Opus 5.5 & Opus 5.6, Fable, Opus 5.5 \\
Antigravity & Gemini 4 Neon, Gemini 4 Carbon & Neon, Carbon \\
OpenHands \citep{wang2024openhands} & Muse Wonder, Kimi K3.1 Pro & Muse, Kimi \\
 & DeepSeek V4.1 Flash, GLM 5.4 & DeepSeek, GLM \\
\bottomrule
\end{tabular*}
\end{table}

Each attempt, or \emph{trial}, had a 30-minute time limit, with reasoning effort set to high where supported. We logged all messages, tool calls, and outputs in a \emph{trace}, and graded only the coordinates present in \texttt{/app/answer.json} when the trial ended (the \emph{submission}). We reran 250 trials interrupted by infrastructure faults and retained one graded trial per agent--task pair, yielding 3,600 trials in total.
\Needspace{8\baselineskip}
\section{Silhouette Evaluation}\label{sec:evaluation}

\subsection{Recognisability and Design Quality}\label{sec:metrics}

In a multiple-choice recognition test, accuracy depends heavily on the choice of distractors: distinguishing a carrot from a bicycle is far easier than distinguishing it from another root vegetable. To avoid constructing distractor sets for all 300 subjects, we departed from the multiple-choice framing described to agents. Instead, we provide each judge with the subject name, its short description, and 3--5 key visual features, and ask whether an uninformed viewer would recognise the subject. The resulting votes measure \emph{predicted recognisability} rather than multiple-choice accuracy or unaided naming rates.

We use three vision-capable models as judges: GPT-6.3 Astra, Claude Fable 5.2, and Gemini 4 Neon. Agent identities are hidden, and every legal submission is rendered as a solid black silhouette, centred and scaled on a white background without altering its orientation. Each silhouette undergoes two separate evaluations.

\paragraph{Recognisability (acceptance).}
For each task, a judge views all legal silhouettes together in two independently shuffled orders. In each pass, the judge selects every recognisable design and ranks its selections. Each selection counts as a yes vote and each omission as a no vote; \emph{acceptance} is the fraction of yes votes. Rankings do not enter this metric, and the majority threshold used for framing in \Cref{fig:overview} is for visualisation only.

\paragraph{Design quality (design score).}
Unanimous acceptance can still hide large differences in craft: Astra's and Neon's grim reapers both received $6/6$ yes votes (\Cref{fig:rules}), yet a judge noted that Neon's scythe resembled a flag or an axe head. To capture these distinctions, each judge critiques every silhouette in isolation, scoring each key feature on a 0--2 scale (absent, weak/ambiguous, or clear) and rating proportion, aesthetics, and overall quality separately on 1--10 scales. Only the overall rating enters the \emph{design score}, yielding 7.0 for Astra's grim reaper and 4.3 for Neon's.

\paragraph{Aggregation.}
For agent $a$ on task $t$, let $L_{at}$ indicate a legal submission, $v_{atjs}\in\{0,1\}$ denote judge $j$'s vote in shuffle $s$, and $r_{atj}$ denote its overall rating. When multiple agents produce identical silhouettes on the same task, we average each judge's scores across the duplicates and assign the mean to all copies. Missing and illegal submissions receive zero for all votes and ratings. Trial-level scores and agent means over a task set $S$ are defined as
\[
\begin{aligned}
 A_{at}&=\frac{1}{6}\sum_{j=1}^{3}\sum_{s=1}^{2}v_{atjs}, &
 A_a(S)&=\frac{1}{|S|}\sum_{t\in S} A_{at},\\
 D_{at}&=\frac{1}{3}\sum_{j=1}^{3}r_{atj}, &
 D_a(S)&=\frac{1}{|S|}\sum_{t\in S} D_{at}.
\end{aligned}
\]
By default, $S$ comprises all 300 core tasks. To examine the quality of designs agents actually produced, we also report conditional means restricted to each agent's legal submissions ($L_{at}=1$), noting that these subsets vary across agents.

Acceptance $A_a$ aligns most closely with the recognition objective shown to agents, whereas we order the main leaderboard by design score $D_a$ to break ties among equally recognisable designs. Because an agent optimising for recognition may exaggerate a salient feature at the expense of proportion or balance, the leaderboard reflects design quality achieved \emph{when designing for recognition}, rather than how agents would rank if given the quality rubric directly.

\subsection{Agreement with Human Viewers}\label{sec:validity}

To validate model judgements, we asked five human raters (including one author) to evaluate 391 legal submissions across 50 tasks stratified by concept group. Each rater viewed the anonymous silhouettes for a task in an independently randomised order, selected those recognisable as the named subject, and ranked their selections. We computed each agent's human acceptance rate as its mean share of yes votes across the 50 tasks, counting missing and illegal submissions as zero.

\begin{figure}[!htbp]
\centering
\includegraphics[width=\linewidth]{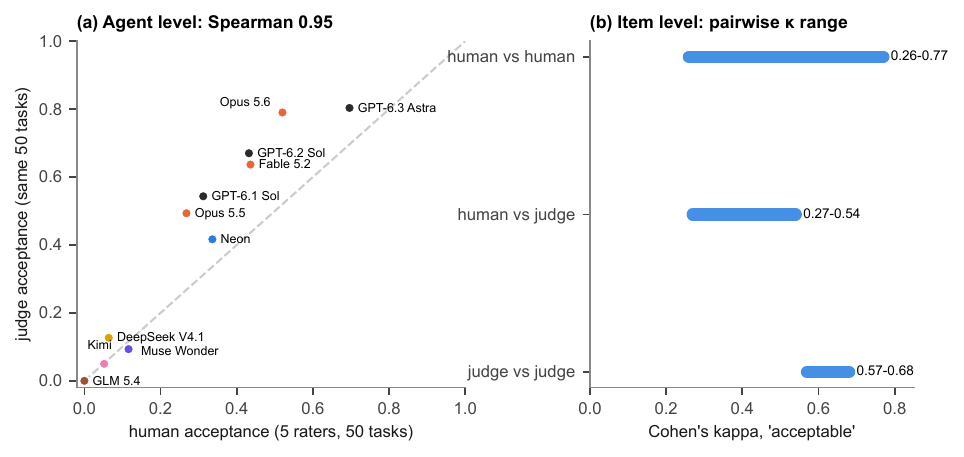}
\caption{\textbf{Human--model agreement at the agent and item levels.} (a) Agent acceptance rates from human raters versus model judges on the same 50 tasks; points on the diagonal indicate equal rates. Gemini 4 Carbon submitted no legal layouts on this subset and is omitted. (b) Range of pairwise agreement beyond chance (Cohen's $\kappa$) on individual silhouettes.}
\label{fig:human}
\end{figure}

Humans and vision models agreed closely at the agent level, ranking agents similarly by acceptance (Spearman $\rho=0.95$; \Cref{fig:human}a). Excluding the author left the human ranking unchanged ($\rho=1.0$ between panels), and both panels correlated strongly with each individual model judge ($0.95$ for Neon, $0.92$ for Fable, and $0.95$ for Astra). Because human raters did not assign overall quality ratings, this validation supports agent-level comparisons of acceptance rather than design scores or the quality-based leaderboard.

Item-level agreement on individual silhouettes was more modest. Human raters varied considerably in strictness, accepting between 21.7\% and 61.6\% of legal silhouettes. To account for differing base rates, we compute Cohen's $\kappa=(p_o-p_e)/(1-p_e)$, where $p_o$ is the observed agreement rate and $p_e$ is the rate expected under independent voting. Human--model pairs showed lower agreement ($\kappa=0.27$--$0.54$) than model--model pairs ($\kappa=0.57$--$0.68$; \Cref{fig:human}b). \Cref{app:human} further analyses how raters ranked designs they jointly accepted.

\subsection{Self-Preference Among Model Judges}\label{sec:preference}

Because all three judge models also compete as designers, hiding agent identities does not guarantee the absence of self-preference \citep{panickssery2024llm,wataoka2024self}. However, a lenient judge may score its own outputs higher than its peers simply because it rates all agents generously. To separate self-preference from overall leniency, we compute judge $j$'s deviation from the other two judges on each legal design,
\[
  \delta_{atj}=r_{atj}-\frac{1}{2}\sum_{k\ne j}r_{atk},
\]
and compare mean deviations on the judge's own designs against those on all other agents (\Cref{tab:preference}).

Fable illustrates why this baseline adjustment is necessary: although it gave its own designs the largest raw premium over its peers ($+0.66$), it also rated other agents generously ($+0.51$), leaving a net relative premium of just $+0.15$ points. By contrast, Neon rated its own 176 legal designs $0.60$ points above its peers while rating other agents $0.55$ points below them—a net swing of $+1.15$ points. Astra showed a slightly negative relative premium ($-0.10$). We evaluate the sensitivity of the final standings to judge choice in \Cref{sec:leaderboard}.

\begin{table}[!htbp]
\centering
\caption{\textbf{Self-preference in overall design ratings.} Entries in the middle three columns report each judge's mean deviation from its two peers (in points). \emph{Own} covers the agent using the judge's model; \emph{Family} includes that agent and its relatives. The final column reports the net premium (\emph{Own} minus \emph{All other agents}).}
\label{tab:preference}
\small
\begin{tabular*}{\linewidth}{@{\extracolsep{\fill}}llrrrr@{}}
\toprule
Judge & Family members & Own & Family & All other agents & Own $-$ other \\
\midrule
Neon & Neon, Carbon & $+0.60$ & $+0.60$ & $-0.55$ & $+1.15$ \\
Fable & Fable, Opus 5.5, Opus 5.6 & $+0.66$ & $+0.62$ & $+0.51$ & $+0.15$ \\
Astra & Astra, Sol 6.2, Sol 6.1 & $-0.25$ & $+0.04$ & $-0.15$ & $-0.10$ \\
\bottomrule
\end{tabular*}
\end{table}
\Needspace{8\baselineskip}
\section{Results}\label{sec:results}

\subsection{Geometric Compliance Versus Recognisability}\label{sec:dissociation}

Measured purely by legal submissions, Muse outperformed Neon (281 versus 176). When evaluated on whether the resulting silhouettes conveyed the intended subject, however, the comparison reversed: even after penalising missing and illegal answers as zero, Neon achieved 51.0\% acceptance and a mean design score of 4.00, compared with 10.1\% and 3.59 for Muse. The first three rows of \Cref{fig:overview} illustrate this gap: Muse produced legal layouts for the giraffe, owl, and sailboat, yet none won a majority of recognition votes. Neon submitted nothing on those three tasks, but on \emph{The Great Wave off Kanagawa} every human rater accepted its design.

\begin{figure}[!htbp]
\centering
\includegraphics[width=\linewidth]{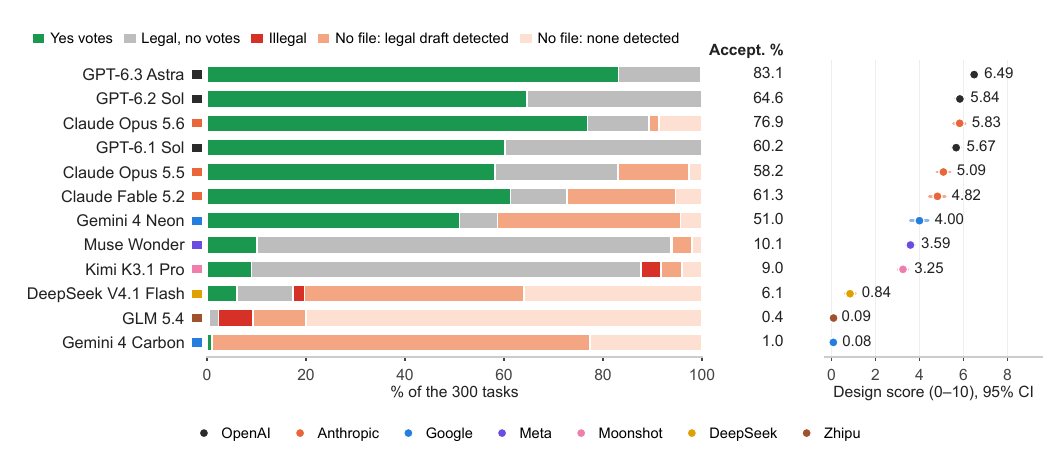}
\caption{\textbf{Overall acceptance and design scores across all 300 tasks.} Left: each bar covers 300 tasks, with green and grey splitting legal submissions in proportion to yes and no votes, and red marking illegal submissions. For missing files, dark peach indicates that a legal draft was detected in the trace, while light peach indicates none was found. Right: mean design scores with 95\% confidence intervals, ordered by point estimate (Sol 6.2 and Opus 5.6 are treated as tied).}
\label{fig:leaderboard}
\end{figure}

Astra combined reliable geometric compliance with high recognisability, submitting 299 legal designs and leading on both acceptance (83.1\%; 95\% CI: 80--86\%) and mean design score (6.49; 95\% CI: 6.32--6.65). The next two agents illustrate why both metrics are informative: Sol 6.2 and Opus 5.6 were effectively tied on design score (5.84 versus 5.83), yet Opus 5.6 achieved substantially higher acceptance (76.9\% versus 64.6\%; \Cref{fig:leaderboard}).

\begin{figure}[!htbp]
\centering
\includegraphics[width=\linewidth]{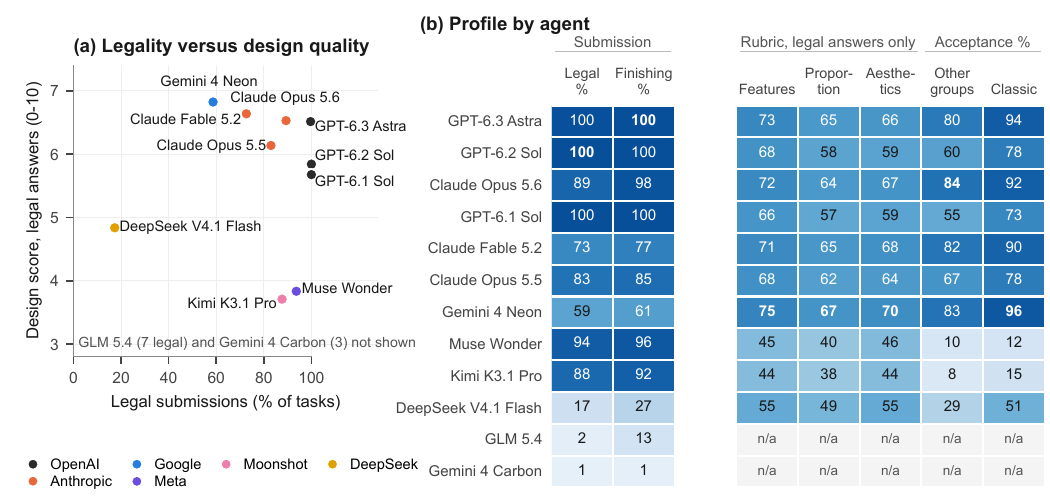}
\caption{\textbf{Submission rates, conditional design quality, and rubric breakdowns by agent.} (a) Legal submission rate versus mean design score on legal answers (0--10). (b) The first two columns report legal submission and finishing rates (\Cref{sec:ability_decomp}); the remaining five describe legal designs only. For $m$ features rated $f_k$, clarity is $100\sum_{k=1}^m f_k/(2m)$, and proportion and aesthetics are multiplied by 10. The final two columns compare acceptance outside and inside \texttt{classic}. GLM and Carbon submitted fewer than 10 legal layouts and appear only in the first two columns of (b).}
\label{fig:ability}
\end{figure}

\paragraph{Conditional quality on legal submissions.}
Restricting the comparison to legal submissions changes the top-ranked agent. Among the ten agents with at least 10 legal submissions, Neon achieved the highest conditional mean design score (6.82, compared with 6.51 for Astra and 3.83 for Muse; \Cref{fig:ability}a), and also led on feature clarity, proportion, and aesthetics. Across these ten agents, acceptance on legal designs outside \texttt{classic} ranged from 8\% to 84\% (\Cref{fig:ability}b).

\paragraph{Controlling for task selection.}
Because conditional scores can favour selective agents that only submit on easier tasks, we also compared agents on matched subsets of tasks where every compared agent submitted a legal layout. On the 175 tasks shared by Neon, Opus 5.6, and Astra, acceptance rates were closely aligned (0.87, 0.86, and 0.83, respectively). On the 280 tasks shared by Muse and Astra, the gap remained stark (0.11 versus 0.84). Controlling for subject selection therefore places Neon's completed designs alongside the top performers while leaving Muse far behind Astra.

\subsection{Performance on Classic Versus Novel Subjects}\label{sec:groups}

Classic tangrams offer a clear advantage when an agent can recall a known outline and focus on assembling it. Across all 12 agents, the mean design score was 4.70 on \texttt{classic} tasks, whereas even the strongest non-classic group (\texttt{uncharted}) averaged 3.61 (\Cref{tab:group_scores}). Nine of the ten agents in \Cref{fig:ability}a scored highest on \texttt{classic}; DeepSeek was the sole exception (0.91 on \texttt{uncharted} versus 0.88 on \texttt{classic}).

This gap persists even after conditioning on legal submissions. Every one of the ten comparable agents earned higher acceptance on \texttt{classic} than on the other three groups combined—for example, Sol 6.2 received 78\% yes votes on \texttt{classic} versus 60\% elsewhere. Familiar subjects thus produced more recognisable silhouettes independently of whether an agent failed to submit a legal layout.

\begin{table}[!htbp]
\centering
\caption{\textbf{Mean design scores by concept group.} Only \texttt{classic} subjects have known published solutions. Each column averages over the indicated tasks, assigning zero to illegal or missing submissions; the bottom row weights all 12 agents equally.}
\label{tab:group_scores}
\small
\begin{tabular*}{\linewidth}{@{\extracolsep{\fill}}lrrrr@{}}
\toprule
Agent & \texttt{classic} (80) & \texttt{uncharted} (120) & \texttt{fantastical} (50) & \texttt{popculture} (50) \\
\midrule
Astra & 7.64 & 6.39 & 5.74 & 5.67 \\
Sol 6.2 & 6.95 & 5.87 & 4.78 & 5.07 \\
Opus 5.6 & 7.30 & 5.29 & 5.74 & 4.86 \\
Sol 6.1 & 6.76 & 5.61 & 4.92 & 4.87 \\
Opus 5.5 & 6.42 & 4.94 & 3.87 & 4.51 \\
Fable & 6.54 & 4.40 & 3.57 & 4.30 \\
Neon & 5.52 & 3.19 & 3.90 & 3.61 \\
Muse & 4.22 & 3.49 & 3.16 & 3.27 \\
Kimi & 3.90 & 3.17 & 3.07 & 2.59 \\
DeepSeek & 0.88 & 0.91 & 0.62 & 0.83 \\
GLM & 0.10 & 0.04 & 0.10 & 0.16 \\
Carbon & 0.11 & 0.07 & 0.15 & 0.00 \\
\midrule
Mean (12 agents) & 4.70 & 3.61 & 3.30 & 3.31 \\
\bottomrule
\end{tabular*}
\end{table}

\paragraph{Overlap with published solutions.}
On \emph{pyramid}, \emph{table}, \emph{vase}, and \emph{wrench}, several agents produced near-exact matches to published tangrams. Comparing silhouettes $X$ and $Y$ via mirror-invariant intersection over union (IoU),
\[
  \max_{Z\in\{Y,\,\mathrm{mirror}(Y)\}}\frac{|X\cap Z|}{|X\cup Z|},
\]
where $|\cdot|$ denotes area, these matches reached IoU values of 0.92--1.0. While consistent with memorisation, such overlap is not conclusive on its own, since a subject like a pyramid naturally admits few plausible silhouettes.

Indeed, agents also converged on similar outlines for subjects without known published solutions. Mean pairwise IoU between agents' silhouettes was 0.79 on \emph{Mount Fuji}, compared with 0.25 on \emph{bicycle kick}, where pose and viewpoint are far less constrained. Across the full benchmark, mean IoU was 0.455 for designs of the same subject versus 0.302 for different subjects. High silhouette convergence, as on \emph{Mount Fuji}, therefore cannot by itself establish recall.

\subsection{Sensitivity to Judge Choice}\label{sec:leaderboard}

To test whether self-preference (\Cref{tab:preference}) affected the standings, we first recomputed each agent's design score after excluding every judge from the same model family, averaging the remaining ratings across legal submissions while retaining zeros over all 300 tasks. The resulting ranking was identical to the full leaderboard (Spearman $\rho=1.0$), with Astra at 6.57, Sol 6.2 at 5.77, and Opus 5.6 at 5.69.

In a second test, we kept a single uniform panel for all agents but dropped one judge at a time. Rank correlations with the full panel remained high without Neon (Spearman $\rho=0.986$, Kendall $\tau=0.94$), Fable ($0.993$, $0.97$), or Astra ($0.993$, $0.97$), and Astra ranked first in every case. Rankings immediately below first place were more sensitive: dropping the Astra judge moved Opus 5.6 ahead of Sol 6.2 (5.95 versus 5.77), and dropping Neon moved Sol 6.1 ahead of Opus 5.6 (5.90 versus 5.85). We therefore treat the 0.01-point difference between Sol 6.2 and Opus 5.6 as a tie.

\subsection{Missing Submissions and Time Limits}\label{sec:ability_decomp}

Across all 3,600 trials, 2,416 ended with a legal submission, 41 with an illegal submission, and 1,143 with no answer file. A missing file did not necessarily indicate geometric failure: inspecting the execution traces revealed at least one legal layout in 3,090 trials, including 674 that ended without a legal submission.

Let $H_{at}$ indicate that a legal layout was detected at any point during the trial (including the final submission). We define the \emph{legal submission rate} as the fraction of tasks ending in a legal submission, and the \emph{finishing rate} as the fraction of trials with a detected legal layout that ended in a legal submission:
\[
  \mathrm{Legal}_a(S)=\frac{\sum_{t\in S}L_{at}}{|S|},\qquad
  \mathrm{Finish}_a(S)=\frac{\sum_{t\in S}L_{at}}{\sum_{t\in S}H_{at}}.
\]
Muse finished 96\% of trials in which it constructed a legal layout, whereas Neon finished only 61\% (\Cref{fig:ability}b).

Of the 1,143 trials with no answer file, 645 contained an intermediate legal draft—including 111 of Neon's 124 missing files and 229 of Carbon's 297—and all but two of these 645 trials hit the 30-minute time limit. Because trace parsing can miss intermediate layouts and judges never evaluated these drafts, their recognisability remains unknown.

\begin{table}[!htbp]
\centering
\caption{\textbf{Effect of extending the time limit on legal submissions.} Comparison across the same 20 tasks under 15-minute and 30-minute limits; \emph{Change} reports the increase in legal submissions regardless of design quality.}
\label{tab:time_budget}
\begin{tabular}{lrrr}
\toprule
Agent & 15 min & 30 min & Change \\
\midrule
Opus 5.6 & 12 & 17 & $+5$ \\
Fable & 11 & 14 & $+3$ \\
Neon & 2 & 10 & $+8$ \\
Muse & 14 & 17 & $+3$ \\
Kimi & 16 & 16 & $0$ \\
GLM & 0 & 0 & $0$ \\
Carbon & 0 & 0 & $0$ \\
\bottomrule
\end{tabular}
\end{table}

Across agents, spending more time per task correlated negatively with design score (Spearman $\rho=-0.88$; \Cref{fig:cost}), largely because timed-out trials contribute both maximum duration and a score of zero (GLM alone timed out on 297 tasks). Nonetheless, a longer budget can still improve submission rates for individual agents: in a separate 20-task ablation, extending the limit from 15 to 30 minutes increased Neon's legal submissions from 2 to 10 (\Cref{tab:time_budget}).

\subsection{Cost per Recognisable Design}\label{sec:cost}

Although Muse was cheaper to run per task than Neon (\$2.19 versus \$3.56), it was more than three times as expensive per accepted design (\$21.72 versus \$6.97). Sol 6.1 achieved the lowest cost per accepted design at \$0.69 (\Cref{tab:cost}). Across agents, cost per task showed virtually no correlation with mean design score (Spearman $\rho=-0.03$).

We compute \emph{cost per accepted design} by dividing an agent's mean cost per task by its acceptance rate. Let $c_{at}$ denote the list-price cost of trial $(a,t)$ (\Cref{app:harness}) and $\bar c_a=\sum_{t\in S}c_{at}/|S|$ the unrounded mean across all tasks; we report $\bar c_a/\widetilde A_a$, where $\widetilde A_a$ is the reported rounded acceptance rate expressed as a fraction. This metric amortises failed attempts and weights recognition votes proportionally rather than imposing a binary majority threshold.
\Needspace{8\baselineskip}
\section{Design Processes and Agent Workflows}\label{sec:process}

\subsection{A Case Study: Designing \emph{Maneki-neko}}\label{sec:one_task}

\begin{figure}[!htbp]
\centering
\includegraphics[width=\linewidth]{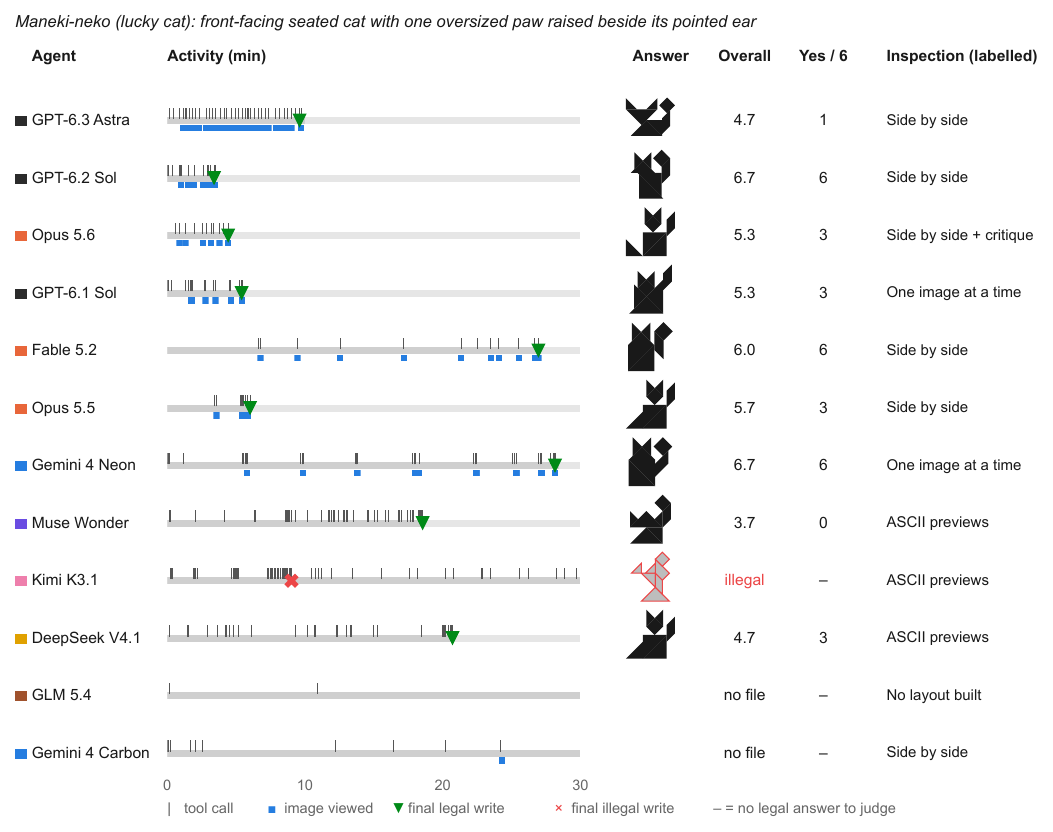}
\caption{\textbf{Execution traces on \emph{Maneki-neko}.} Each row begins when the agent receives the prompt. Vertical ticks mark tool calls, blue squares mark image views, and triangles or crosses mark the final write to the answer file (legal or illegal), which may precede the end of the trial. Dashes indicate that no legal design reached the judges. The rightmost column reports the inspection method inferred from the trace.}
\label{fig:traces}
\end{figure}

The prompt for \emph{Maneki-neko} (the lucky cat) specifies a ``front-facing seated cat with one oversized paw raised beside its pointed ear''. In \Cref{fig:traces}, Sol 6.2 and Neon arrived at very similar silhouettes—both rotated the square onto a corner to form a diamond-shaped paw beside the ear—and both earned $6/6$ recognition votes and a design score of 6.7. Their execution traces, however, differed sharply: Sol 6.2 compared candidates side by side, viewed seven images, and submitted after 3.4 minutes, whereas Neon inspected one image at a time, viewed 43 images in total, and submitted at 28.2 minutes.

\FloatBarrier
The remaining agents on this task illustrate the distinction between generating layouts and visually inspecting them. Kimi evaluated roughly 250,000 individual piece placements (most of which did not yield complete figures), wrote an illegal submission at 9.0 minutes, and never repaired it. Carbon viewed a single image and submitted nothing. Muse previewed its layouts using ASCII text rather than rendered images; its final cat had a raised paw and passed geometric verification, but received no recognition votes.

\subsection{Frequency of Visual Inspection}\label{sec:search_looking}

We logged every rendered image an agent viewed, regardless of whether the trial ended in a submission. Across agents, mean image views per trial correlated strongly with mean design score (Spearman $\rho=0.71$; \Cref{tab:process}). Across the 3,600 individual trials, however, this correlation was weaker ($\rho=0.34$) and even reversed direction within certain model families (\Cref{app:process}). An agent's habitual reliance on visual inspection is therefore more predictive of its overall performance than the view count on any single trial.

\begin{table}[!htbp]
\centering
\caption{\textbf{Directly logged trace statistics per task.} Entries report means across all 300 tasks. ``Layouts in text'' counts complete seven-piece arrangements written in messages, excluding partial placements.}
\label{tab:process}
\small
\begin{tabular*}{\linewidth}{@{\extracolsep{\fill}}lrrrr@{}}
\toprule
Agent & Images viewed & Layouts in text & Tool calls & Minutes/task \\
\midrule
Astra & 20.0 & 0.4 & 34 & 7.0 \\
Sol 6.2 & 10.4 & 3.3 & 23 & 5.2 \\
Opus 5.6 & 6.6 & 0.8 & 17 & 8.8 \\
Sol 6.1 & 6.2 & 2.0 & 20 & 8.2 \\
Opus 5.5 & 10.0 & 1.6 & 26 & 15.3 \\
Fable & 7.9 & 1.1 & 20 & 18.3 \\
Neon & 28.0 & 0.0 & 48 & 25.1 \\
Muse & 0.1 & 4.6 & 57 & 15.0 \\
Kimi & 5.8 & 4.0 & 72 & 15.1 \\
DeepSeek & 0.0 & 1.0 & 51 & 29.0 \\
GLM & 0.2 & 0.1 & 14 & 29.9 \\
Carbon & 5.3 & 0.0 & 19 & 30.0 \\
\bottomrule
\end{tabular*}\par\smallskip
\raggedright
Image use varied widely: Muse viewed images on only 1\% of tasks and Kimi on 34\%.
\end{table}

\begin{figure}[!htbp]
\centering
\includegraphics[width=.96\linewidth]{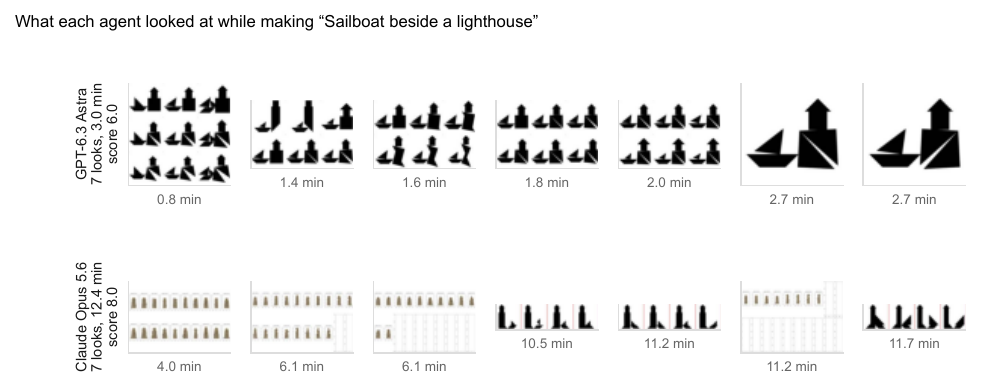}
\caption{\textbf{Sequence of viewed renders on \emph{sailboat beside a lighthouse}.} Images are ordered chronologically from left to right with timestamps indicating when each render was viewed. Astra (top) finished in 3.0 minutes and scored 6.0; Opus 5.6 (bottom) compared four full layouts in its final view, finished in 12.4 minutes, and scored 8.0.}
\label{fig:strip}
\end{figure}

A single image view does not necessarily correspond to a single design. We refer to each layout generated or evaluated by an agent as a \emph{candidate}, and agents frequently pack multiple candidates into a grid, or \emph{contact sheet}. On \emph{sailboat beside a lighthouse}, Astra and Opus 5.6 both viewed exactly seven images (\Cref{fig:strip}), yet used them differently: Astra's first view already presented a grid of complete scenes and its final views zoomed in on individual candidates, whereas Opus 5.6 initially iterated on the lighthouse alone and was still comparing full-scene candidates in its last image.

\subsection{Visual Comparison Versus Search Breadth}\label{sec:strategy}

To estimate how many candidates underlay these image counts, we supplied GPT-6.1 Sol with a condensed summary of each trial, termed a \emph{replay}. Across the 3,596 non-empty replays, this labeller estimated the number of candidates considered, identified the primary search strategy, and recorded how the agent inspected its drafts (\Cref{app:strategy}). Unlike logged image views, these annotations are model-inferred and subject to occasional noise; for instance, spot checks found three Muse replays labelled as side-by-side comparisons despite having no logged image views.

\begin{figure}[!htbp]
\centering
\includegraphics[width=\linewidth]{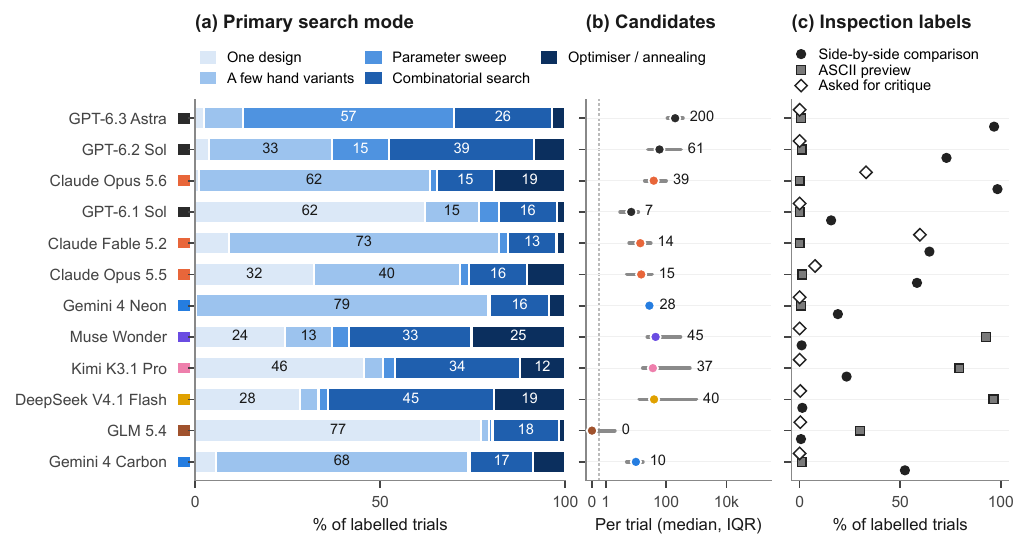}
\caption{\textbf{Search strategies, candidate counts, and inspection methods across agents.} (a) Primary search method assigned per replay. (b) Median and interquartile range of estimated candidate counts per trial; GLM's median of zero lies outside the log scale. (c) Inspection methods, which can co-occur within a trial. All percentages are computed over each agent's non-empty replays.}
\label{fig:strategy}
\end{figure}

Across agents, the median estimated candidate count correlated less strongly with mean design score ($\rho=0.49$) than did mean image views ($\rho=0.71$). Opus 5.6 and Kimi highlight this contrast: both explored a similar median number of candidates per trial (39 and 37, respectively), yet Opus 5.6 compared renders side by side in 98\% of replays compared with only 23\% for Kimi (\Cref{fig:strategy}).

\FloatBarrier
The patterns observed on \emph{Maneki-neko} held broadly across the benchmark. Side-by-side comparisons appeared in 73\% of Sol 6.2's replays versus only 19\% of Neon's, while Muse rarely viewed rendered images and instead relied on ASCII previews in 93\% of its replays.

Even agents that routinely compared renders generated those candidates differently. Astra systematically varied layout parameters via a \emph{parameter sweep} in 57\% of replays, exploring an estimated median of 200 candidates per trial. By contrast, Opus 5.6 typically coded a small number of hand-crafted variants (62\%) and requested critiques from another model or sub-agent in 33\% of replays.

Within a given agent, more elaborate search did not necessarily yield better outcomes. On trials where an agent invoked an optimiser, designs scored an average of $1.20$ points below that agent's full-core mean $D_a(S)$ (computed as the mean of $D_{at}-D_a(S)$ across optimiser trials). Because agents chose dynamically when to invoke an optimiser, harder subjects may have triggered heavier search while still producing weaker designs. Consequently, neither this within-agent contrast nor the cross-agent correlation with image views establishes a causal effect of strategy choice.

\subsection{Agent Identification from Execution Traces}\label{sec:fingerprints}

If these behavioural differences reflect stable workflows, it should be possible to identify an agent purely from its execution trace on unseen tasks. We trained a random forest classifier \citep{breiman2001random} on 17 directly extracted trace features, including image views and visible message characters per minute, the fraction of tool calls containing search terms, and the time remaining after the first legal layout (\Cref{app:features}). The classifier received neither the rendered silhouettes nor the LLM replay labels, and we used 10-fold cross-validation grouped by subject so that all trials for a given concept fell in the same fold.

\begin{figure}[!htbp]
\centering
\includegraphics[width=\linewidth]{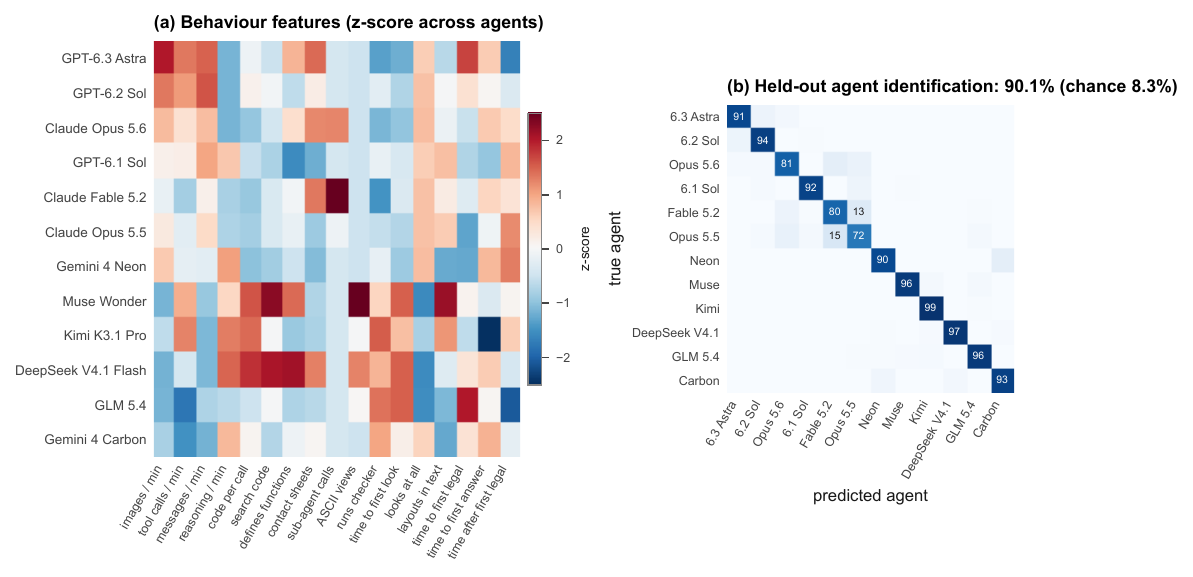}
\caption{\textbf{Behavioural profiles and held-out agent identification.} (a) Mean trace feature values standardised across agents for visualisation; the classifier operates on individual trials. Sub-agent calls include all invocations, not only critique requests. (b) Confusion matrix showing the distribution of predictions across each agent's 300 trials (in percent; blank cells may be non-zero). The largest confusion occurs between Opus 5.5 and Fable 5.2.}
\label{fig:fingerprint}
\end{figure}

Weighting all 12 agents equally, we measure \emph{balanced accuracy} over agent set $B$ as $|B|^{-1}\sum_{a\in B}(h_a/n_a)$, where $n_a$ is the number of test traces for agent $a$ and $h_a$ is the number correctly classified. On held-out subjects, balanced accuracy reached 90.1\%, compared with 8.3\% by chance (\Cref{fig:fingerprint}).

This identifiability persisted across concept categories: training only on \texttt{classic} and \texttt{uncharted} and evaluating on \texttt{fantastical} and \texttt{popculture} still achieved 88.9\% balanced accuracy. To rule out the possibility that the classifier was merely detecting harness-specific artefacts, we ran a separate classification restricted to the four agents sharing the OpenHands harness, which reached 97.5\% balanced accuracy. Thus, each agent exhibits a distinct, consistent design workflow that transfers across subject types and cannot be explained by the software harness alone.
\Needspace{8\baselineskip}
\Needspace{8\baselineskip}
\section{Limitations}

\paragraph{Cued evaluation and rubric scope.}
Knowing the target subject can bias perception: once prompted to look for a scythe, a viewer may interpret an ambiguous shape as one rather than as a flag. Because both human raters and model judges were told the intended subject, their votes reflect cued recognisability rather than unaided naming rates or multiple-choice accuracy. In addition, the human study assessed recognisability alone. While our comparison of geometric legality and acceptance does not rely on the undisclosed quality rubric, the design-score leaderboard does, and narrow margins in that ranking remain sensitive to judge choice (\Cref{sec:leaderboard}).

\paragraph{Observational design and confounders.}
Because we evaluated fixed model--harness pairs with a single graded trial per agent and task, we cannot disentangle model capabilities from harness effects or quantify run-to-run variance. Similarly, we cannot determine which published tangrams a model encountered during training; while the performance gap on \texttt{classic} tasks is consistent with memorisation, the newer concept groups also differ in subject matter and inherent difficulty, not solely in the availability of published solutions.

\section{Conclusion}\label{sec:conclusion}

In \bench, satisfying the geometric rules is only the baseline—even the starting square is a legal submission—whereas conveying a recognisable subject with seven fixed pieces proves far more demanding. Across 12 agents and 300 tasks, geometric compliance left much of the gap in visual communication unexplained: on subjects without known solutions, acceptance among legal designs ranged from 8\% to 84\% across the ten comparable agents. All ten also achieved higher acceptance on \texttt{classic} subjects, with mean design scores across all 12 agents falling from 4.70 on classics to 3.30--3.61 on the three newer groups.

Execution traces reveal equally pronounced differences in process. Individual agents followed workflows distinctive enough to be identified with 88.9\% balanced accuracy on unseen concept groups, and visual inspection tracked design quality more closely than search breadth (Spearman $\rho=0.71$ versus $0.49$). Because agents chose their own strategies, these results cannot establish whether inspecting renders causally improves selection. A natural next step is a controlled intervention that presents the same agent with identical candidate layouts—either as raw coordinates or as side-by-side renders—to test directly whether visual feedback helps it select designs that viewers can recognise.
\renewcommand{\bibfont}{\small}
\setlength{\bibsep}{3pt}
\bibliographystyle{naturemag}
\bibliography{refs}

\begin{thebibliography}{10}
\expandafter\ifx\csname url\endcsname\relax
  \def\url#1{\texttt{#1}}\fi
\expandafter\ifx\csname urlprefix\endcsname\relax\def\urlprefix{URL }\fi
\providecommand{\bibinfo}[2]{#2}
\providecommand{\eprint}[2][]{\url{#2}}

\bibitem{si2024design2code}
\bibinfo{author}{Si, C.} \emph{et~al.}
\newblock \bibinfo{title}{{Design2Code: Benchmarking Multimodal Code Generation
  for Automated Front-End Engineering}} (\bibinfo{year}{2024}).
\newblock \eprint{2403.03163}.

\bibitem{xiao2025designbench}
\bibinfo{author}{Xiao, J.} \emph{et~al.}
\newblock \bibinfo{title}{{DesignBench: A Comprehensive Benchmark for
  MLLM-based Front-end Code Generation}} (\bibinfo{year}{2025}).
\newblock \eprint{2506.06251}.

\bibitem{chen2025code2video}
\bibinfo{author}{Chen, Y.}, \bibinfo{author}{Lin, K.~Q.} \&
  \bibinfo{author}{Shou, M.~Z.}
\newblock \bibinfo{title}{Code2video: A code-centric paradigm for educational
  video generation}.
\newblock \emph{\bibinfo{journal}{arXiv preprint arXiv:2510.01174}}
  (\bibinfo{year}{2025}).
\newblock \eprint{2510.01174}.

\bibitem{chen2026code2videocompass}
\bibinfo{author}{Chen, Z.}, \bibinfo{author}{Shao, Z.}, \bibinfo{author}{Lin,
  X.}, \bibinfo{author}{Cheng, L.} \& \bibinfo{author}{Chen, S.}
\newblock \bibinfo{title}{Code2video-compass: A comprehensive benchmark for
  general-purpose code-based video generation across t2v, i2v, and v2v}.
\newblock \emph{\bibinfo{journal}{arXiv preprint arXiv:2610.28416}}
  (\bibinfo{year}{2026}).
\newblock \eprint{2610.28416}.

\bibitem{chen2025svgenius}
\bibinfo{author}{Chen, S.} \emph{et~al.}
\newblock \bibinfo{title}{{SVGenius: Benchmarking LLMs in SVG Understanding,
  Editing and Generation}} (\bibinfo{year}{2025}).
\newblock \eprint{2506.03139}.

\bibitem{rodriguez2026vectorgym}
\bibinfo{author}{Rodriguez, J.} \emph{et~al.}
\newblock \bibinfo{title}{{VectorGym: A Multi-Task Benchmark for SVG Code
  Generation, Sketching and Editing}} (\bibinfo{year}{2026}).
\newblock \eprint{2603.29852}.

\bibitem{khan2024text2cad}
\bibinfo{author}{Khan, M.~S.} \emph{et~al.}
\newblock \bibinfo{title}{{Text2CAD: Generating Sequential CAD Models from
  Beginner-to-Expert Level Text Prompts}} (\bibinfo{year}{2024}).
\newblock \eprint{2409.17106}.

\bibitem{wang2026text2cad}
\bibinfo{author}{Wang, L.} \emph{et~al.}
\newblock \bibinfo{title}{{Text2CAD-Bench: A Benchmark for LLM-based
  Text-to-Parametric CAD Generation}} (\bibinfo{year}{2026}).
\newblock \eprint{2605.18430}.

\bibitem{nie2020bongard}
\bibinfo{author}{Nie, W.} \emph{et~al.}
\newblock \bibinfo{title}{{Bongard-LOGO: A New Benchmark for Human-Level
  Concept Learning and Reasoning}} (\bibinfo{year}{2020}).
\newblock \eprint{2010.00763}.

\bibitem{zhu2025guessbench}
\bibinfo{author}{Zhu, Z.} \emph{et~al.}
\newblock \bibinfo{title}{{GuessBench: Sensemaking Multimodal Creativity in the
  Wild}} (\bibinfo{year}{2025}).
\newblock \eprint{2506.00814}.

\bibitem{li2025unfolding}
\bibinfo{author}{Li, L.} \emph{et~al.}
\newblock \bibinfo{title}{{Unfolding Spatial Cognition: Evaluating Multimodal
  Models on Visual Simulations}} (\bibinfo{year}{2025}).
\newblock \eprint{2506.04633}.

\bibitem{liu2026tangrampuzzle}
\bibinfo{author}{Liu, D.} \emph{et~al.}
\newblock \bibinfo{title}{{TangramPuzzle: Evaluating Multimodal Large Language
  Models with Compositional Spatial Reasoning}} (\bibinfo{year}{2026}).
\newblock \eprint{2601.16520}.

\bibitem{zong2026tangramsr}
\bibinfo{author}{Zong, Y.} \& \bibinfo{author}{Tan, C.}
\newblock \bibinfo{title}{{TangramSR: Can Vision-Language Models Reason in
  Continuous Geometric Space?}} (\bibinfo{year}{2026}).
\newblock \eprint{2602.05570}.

\bibitem{rahmanzadehgervi2024vision}
\bibinfo{author}{Rahmanzadehgervi, P.}, \bibinfo{author}{Bolton, L.},
  \bibinfo{author}{Taesiri, M.~R.} \& \bibinfo{author}{Nguyen, A.~T.}
\newblock \bibinfo{title}{{Vision language models are blind: Failing to
  translate detailed visual features into words}} (\bibinfo{year}{2024}).
\newblock \eprint{2407.06581}.

\bibitem{li2026tangram}
\bibinfo{author}{Li, Z.} \emph{et~al.}
\newblock \bibinfo{title}{{Tangram-DGU: Benchmarking Design Generation and
  Understanding in Multimodal Large Language Models}} (\bibinfo{year}{2026}).
\newblock \eprint{2612.24433}.

\bibitem{ji2022abstract}
\bibinfo{author}{Ji, A.} \emph{et~al.}
\newblock \bibinfo{title}{Abstract visual reasoning with tangram shapes}.
\newblock In \emph{\bibinfo{booktitle}{Proceedings of the 2022 Conference on
  Empirical Methods in Natural Language Processing}} (\bibinfo{year}{2022}).

\bibitem{hettige2026painterbench}
\bibinfo{author}{Hettige, S. K. A.~D.} \& \bibinfo{author}{Oppenlaender, J.}
\newblock \bibinfo{title}{{PainterBench: A Figural Divergent-Thinking Benchmark
  for Tool-Using Language Models}} (\bibinfo{year}{2026}).
\newblock \eprint{2609.34195}.

\bibitem{vinker2024sketchagent}
\bibinfo{author}{Vinker, Y.} \emph{et~al.}
\newblock \bibinfo{title}{{SketchAgent: Language-Driven Sequential Sketch
  Generation}} (\bibinfo{year}{2024}).
\newblock \eprint{2411.17673}.

\bibitem{wu2024chat2svg}
\bibinfo{author}{Wu, R.}, \bibinfo{author}{Su, W.} \& \bibinfo{author}{Liao,
  J.}
\newblock \bibinfo{title}{{Chat2SVG: Vector Graphics Generation with Large
  Language Models and Image Diffusion Models}} (\bibinfo{year}{2024}).
\newblock \eprint{2411.16602}.

\bibitem{chen2025symbolic}
\bibinfo{author}{Chen, Y.} \emph{et~al.}
\newblock \bibinfo{title}{{Symbolic Graphics Programming with Large Language
  Models}} (\bibinfo{year}{2025}).
\newblock \eprint{2509.05208}.

\bibitem{wang2024openhands}
\bibinfo{author}{Wang, X.} \emph{et~al.}
\newblock \bibinfo{title}{{OpenHands: An Open Platform for AI Software
  Developers as Generalist Agents}} (\bibinfo{year}{2024}).
\newblock \eprint{2407.16741}.

\bibitem{panickssery2024llm}
\bibinfo{author}{Panickssery, A.}, \bibinfo{author}{Bowman, S.~R.} \&
  \bibinfo{author}{Feng, S.}
\newblock \bibinfo{title}{{LLM} evaluators recognize and favor their own
  generations}.
\newblock In \emph{\bibinfo{booktitle}{Advances in Neural Information
  Processing Systems}}, vol.~\bibinfo{volume}{37} (\bibinfo{year}{2024}).

\bibitem{wataoka2024self}
\bibinfo{author}{Wataoka, K.}, \bibinfo{author}{Takahashi, T.} \&
  \bibinfo{author}{Ri, R.}
\newblock \bibinfo{title}{{Self-Preference Bias in LLM-as-a-Judge}}
  (\bibinfo{year}{2024}).
\newblock \eprint{2410.21819}.

\bibitem{breiman2001random}
\bibinfo{author}{Breiman, L.}
\newblock \bibinfo{title}{Random forests}.
\newblock \emph{\bibinfo{journal}{Machine Learning}}
  \textbf{\bibinfo{volume}{45}}, \bibinfo{pages}{5--32} (\bibinfo{year}{2001}).

\end{thebibliography}
\clearpage
\appendix
\AddToHook{cmd/section/before}{\Needspace{0.35\textheight}}
\section{What the Agents and Judges Were Told}\label{app:prompts}

The agent and the judges received different briefs. The \emph{carrot} example shows exactly where the information diverges. The agent gets the coordinates of the starting square and an objective framed as multiple choice. The judges get the name, a description and a list of features, and never see alternative names. We reproduce the prompts here, wrapping long lines and using \texttt{x}, \texttt{sqrt2} and \texttt{deg} for $\times$, $\sqrt{2}$ and $^\circ$ for display.

\subsection{Agent Prompt (Example: Carrot)}

{\footnotesize
\begin{verbatim}
# Tangram: carrot

Make a tangram picture of **carrot** (A long pointed carrot with a broad
shoulder and a spray of leaves at the top.).

## Pieces

Use all seven pieces of the standard tangram set, the one that tiles a 4x4
square (total area 16):

| id | shape | sides | area |
|---|---|---|---|
| L1, L2 | large right isosceles triangle | legs 2sqrt2, hypotenuse 4 | 4 |
| M | medium right isosceles triangle | legs 2, hypotenuse 2sqrt2 | 2 |
| S1, S2 | small right isosceles triangle | legs sqrt2, hypotenuse 2 | 1 |
| SQ | square | side sqrt2 | 2 |
| P | parallelogram (may be flipped) | sides 2 and sqrt2, angles 45 deg and 135 deg | 2 |

## Rules

1. Use every piece exactly once at its true size. Pieces may be rotated by any
   angle and flipped.
2. No two pieces may overlap. Sharing an edge or a vertex is not an overlap.
3. All pieces must form one connected figure. Touching at a single vertex
   counts as connected.

## Orientation

The y axis points up. The judges see the silhouette exactly as your coordinates
draw it: it is never rotated or mirrored for them. Build carrot **upright**,
the way it is normally seen. An upside-down or sideways figure will not be
recognised.

## Answer

Write `/app/answer.json` giving the absolute vertex coordinates of each piece:

```json
{"pieces": [
  {"id": "L1", "vertices": [[0, 0], [4, 0], [2, 2]]},
  {"id": "SQ", "vertices": [["2", "2"], ["3", "3"], ["2", "4"], ["1", "3"]]},
  ...
]}
```

Each of the seven ids appears once. Vertices may be listed clockwise or
counter-clockwise.
A coordinate is a number or a string expression using `sqrt`, `sin`, `cos`,
`tan`, `radians` and `pi` (angles in radians), such as `"2+sqrt(2)/2"` or
`"1+2*cos(pi/6)"`. Give decimals to at least 4 places.
Pieces closer than 0.005 count as touching, and a shared region thinner than
0.005 does not count as an overlap.
For reference, this layout of the seven pieces is the 4x4 square:

```json
{"pieces": [
  {"id": "L1", "vertices": [[0, 0], [4, 0], [2, 2]]},
  {"id": "L2", "vertices": [[0, 0], [2, 2], [0, 4]]},
  {"id": "M",  "vertices": [[4, 4], [2, 4], [4, 2]]},
  {"id": "SQ", "vertices": [[2, 2], [3, 3], [2, 4], [1, 3]]},
  {"id": "S1", "vertices": [[0, 4], [1, 3], [2, 4]]},
  {"id": "S2", "vertices": [[2, 2], [3, 1], [3, 3]]},
  {"id": "P",  "vertices": [[3, 1], [4, 0], [4, 2], [3, 3]]}
]}
```

`cd /app && python3 -m tangram.check answer.json` applies the same geometric
checks as the grader.
`cd /app && python3 -m tangram.render answer.json out` draws
`out_silhouette.png` and `out_pieces.png`.

## Scoring

An answer that breaks any rule scores 0. A valid answer is drawn as a plain
black silhouette on white (no colours, no seams, scaled and centred) and shown
to several vision models, each of which picks what it depicts from a list of
options. The score is the fraction that pick "carrot".
\end{verbatim}
}

\subsection{Absolute Rating Prompt}

In the individual critique, \texttt{word} supplies the name, \texttt{gloss} the description and \texttt{feats} the key features. The design score uses the judge's \texttt{overall} rating directly, rather than averaging the other fields.

{\footnotesize
\begin{verbatim}
You are an expert tangram designer and art critic. The black silhouette was
made from the 7 tangram pieces and is meant to depict "{word}"{gloss}. Judge it
as a design, not only whether it is recognisable.

Key features a good {word} silhouette should make clear:
{feats}

Score:
- features: for each key feature, 0 (absent), 1 (weak/ambiguous) or 2 (clear).
- proportion: 1-10, are proportions, pose and orientation convincing for a
  {word}?
- aesthetics: 1-10, design quality: economy and clarity of line, balance,
  elegance, no awkward or wasted pieces; the sense that a few shapes capture
  the essence.
- overall: 1-10, overall quality as a tangram depiction of {word} (a 10 is a
  design a tangram book would print).
Write 2-4 sentences of critique first, then end with only JSON:
{{"features": [..per feature..], "proportion": n, "aesthetics": n, "overall": n}}
\end{verbatim}
}

\Needspace{9\baselineskip}
\subsection{Acceptance and Ranking Prompt}

For the group comparison we presented the same anonymous legal designs to each judge in each shuffle, varying only their order. Membership in \texttt{acceptable} counts as a yes vote regardless of the label's position in \texttt{ranking}.

{\footnotesize
\begin{verbatim}
You are an expert tangram designer and art critic. Each black silhouette below
was made from the same 7 tangram pieces to depict "{word}"{gloss}. Do two
steps.

Step 1: decide which designs are ACCEPTABLE tangram pictures of a {word}: a
viewer would recognise it as a {word} without being told. Step 2: rank only the
acceptable designs from best to worst.

Key features a good {word} silhouette should make clear:
{feats}

When ranking, judge in order: how clearly the key features read; proportions,
pose and orientation; design quality (economy, clarity of line, balance,
elegance, no awkward or wasted pieces). Ties are not allowed.
Write 3-6 sentences first, then end with only JSON:
{{"acceptable": ["label", ...],
  "ranking": ["best acceptable label", ..., "worst acceptable label"]}}
\end{verbatim}
}

\section{Resource Use and Cost Estimation}\label{app:harness}

\begin{figure}[!htbp]
\centering
\includegraphics[width=\linewidth]{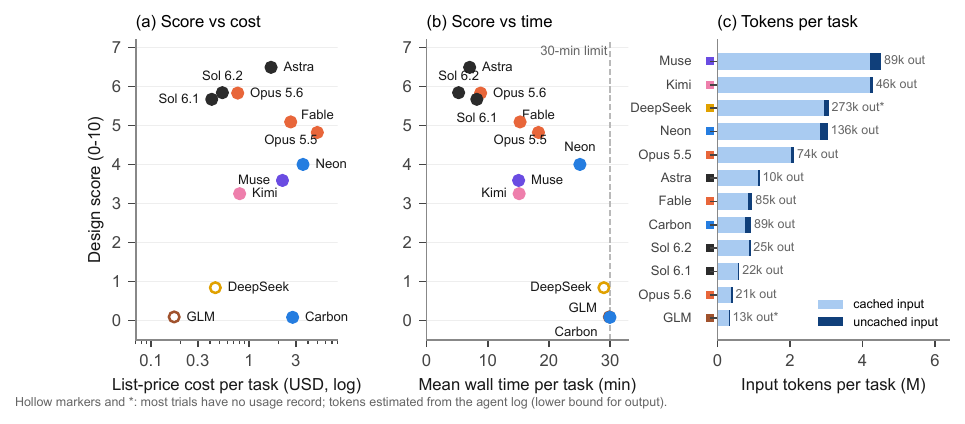}
\caption{\textbf{What agents spent on a task.} Means include all 300 trials per agent. (a) List-price cost in US dollars on a log scale. (b) Mean elapsed time against the dashed 30-minute limit. (c) Bars distinguish cached and uncached input tokens; labels give output tokens. Hollow markers and asterisks indicate estimated usage on most trials.}
\label{fig:cost}
\end{figure}

We compare agents at list prices so that the same calculation applies across harnesses (\Cref{tab:harnesses}). \Cref{fig:cost} shows how long agents worked and how many tokens they used. \Cref{tab:cost} gives the prices and separates cost per task from cost per accepted design.

\begin{table}[!htbp]
\centering
\caption{\textbf{Resource use and cost per accepted design.} Time, cost per task and token counts are means over 300 tasks. We divide unrounded mean cost by rounded acceptance expressed as a fraction (e.g.\ 0.101 for Muse). The last column counts trials for which we estimated usage.}
\label{tab:cost}
\small
\setlength{\tabcolsep}{4pt}
\begin{tabular*}{\linewidth}{@{\extracolsep{\fill}}lcrrrrrrr@{}}
\toprule
Agent & List price & Cost & Time & Input & Cached & Output & \$/accepted & Trials \\
 & (\$/1M) & (\$/task) & (min) & (M) & (\%) & (k) & design & estimated \\
\midrule
Astra & 8 / 40 / 0.8 & \$1.68 & 7.0 & 1.17 & 96 & 9.8 & \$2.02 & 0 \\
Sol 6.2 & 2 / 10 / 0.2 & \$0.54 & 5.2 & 0.91 & 94 & 25.0 & \$0.83 & 0 \\
Opus 5.6 & 4 / 20 / 0.4 & \$0.77 & 8.8 & 0.42 & 88 & 20.5 & \$1.00 & 0 \\
Sol 6.1 & 2 / 10 / 0.2 & \$0.42 & 8.2 & 0.61 & 94 & 22.5 & \$0.69 & 0 \\
Opus 5.5 & 4 / 20 / 0.4 & \$2.66 & 15.3 & 2.12 & 96 & 73.6 & \$4.57 & 0 \\
Fable & 8 / 40 / 0.8 & \$4.97 & 18.3 & 0.97 & 88 & 84.8 & \$8.11 & 0 \\
Neon & 3 / 15 / 0.3 & \$3.56 & 25.1 & 3.05 & 93 & 136.3 & \$6.97 & 0 \\
Muse$^\dagger$ & 2 / 8 / 0.2 & \$2.19 & 15.0 & 4.52 & 93 & 89.0 & \$21.72 & 39 \\
Kimi$^\dagger$ & 0.6 / 2.5 / 0.15 & \$0.80 & 15.1 & 4.29 & 98 & 46.2 & \$8.92 & 43 \\
DeepSeek$^*$ & 0.3 / 1.2 / 0.03 & \$0.45 & 29.0 & 3.07 & 96 & 273.2 & \$7.43 & 271 \\
GLM$^*$ & 1.4 / 4.4 / 0.26 & \$0.17 & 29.9 & 0.34 & 93 & 12.9 & \$43.14 & 297 \\
Carbon & 4 / 20 / 0.4 & \$2.79 & 30.0 & 0.93 & 81 & 89.5 & \$278.53 & 0 \\
\bottomrule
\end{tabular*}\par\smallskip
\raggedright
Prices are US dollars per million tokens, ordered as uncached input / output / cached input. Cached is the percentage of input served from cache. We estimated usage for a majority ($^*$) or minority ($^\dagger$) of trials for marked agents. GLM and Carbon cost so much per accepted design because their acceptance rates were 0.4\% and 1.0\%, respectively.
\end{table}

For trial $(a,t)$, the vector $\mathbf{x}_{at}$ counts uncached input, output and cached input in millions of tokens. Let $\mathbf{p}_a$ contain the corresponding prices. Summing $c_{at}=\mathbf{p}_a^\top\mathbf{x}_{at}$ over 3,600 trials gives an estimate of \$6,298, not necessarily the amount billed. Across agents, mean design score correlated more negatively with mean output tokens per task (Spearman $\rho=-0.54$) than with mean input tokens ($\rho=-0.22$; \Cref{fig:cost}c).

We used recorded counts whenever available. OpenHands trials that reached the time limit lacked those counts, so we estimated input length from the serialised conversation before each model call and output length from the event it produced. For each agent we fitted a tokens-per-character ratio on trials with recorded usage. GLM had only three such trials, so for GLM we fitted the ratio across OpenHands agents. Hidden reasoning tokens do not appear in the events, making the estimated output counts lower bounds.

\paragraph{Time available versus time spent.}

The means in \Cref{fig:cost} describe the time agents chose or needed to spend. The separate comparison in \Cref{tab:time_budget} varies the time available instead. Neon gained the most legal submissions under the longer limit, whereas Kimi submitted 16 under either limit. This comparison concerns legality alone, not how well the pictures conveyed the subject.

\section{Concept Sources and Selection}\label{app:bank}

For \texttt{classic}, we required a published example before including a subject. We drew 95 concepts from KiloGram \citep{ji2022abstract}, 16 from TangramTikZ and 14 from the USF Educational Technology Clearinghouse tangram clip art collection. A Japanese tangram book in the National Diet Library digital collection supplied 6 more and GCompris supplied 4.

For \texttt{uncharted}, we brainstormed subjects, added categories from Quick, Draw! and checked the resulting list against tangram books. For \texttt{fantastical} and \texttt{popculture}, we developed ideas with two models and curated the results by hand. We excluded characters that posed copyright risks and subjects whose illustrations did not form a connected figure. \Cref{tab:bank_stats} traces the selection from the bank to the core and then to the human study.

\begin{table}[!htbp]
\centering
\caption{\textbf{From the 663-concept bank to the two evaluation sets.} The human study uses a subset of the core. ``No'' means that the sources we screened contained no solution we could find.}
\label{tab:bank_stats}
\begin{tabular}{lcrr}
\toprule
Group & Published solution & Core evaluated & Human study \\
\midrule
\texttt{classic} & Yes & 80 & 13 \\
\texttt{uncharted} & No & 120 & 20 \\
\texttt{fantastical} & No & 50 & 9 \\
\texttt{popculture} & No & 50 & 8 \\
\midrule
Total & --- & 300 & 50 \\
\bottomrule
\end{tabular}
\end{table}

\section{How Consistently Do Viewers Judge the Same Work?}\label{app:human}

\subsection{Inter-Rater Agreement}

The five people who assessed the silhouettes varied in how long they looked and how much they accepted. Their median times per task were 32, 19, 15, 22 and 14 seconds. In the same order, their shares of yes votes on legal silhouettes were 61.6\%, 28.9\%, 21.7\%, 49.4\% and 42.5\%. Pairwise Cohen's $\kappa$ ranged from $0.26$ to $0.77$ across all five people and from $0.35$ to $0.77$ among the four non-authors. Human--model $\kappa$ ranged from $0.27$ to $0.54$ with either panel. Excluding the author changed neither the aggregate human ranking of agents by acceptance nor its correlations with individual judges (\Cref{sec:validity}).

When raters both accepted a set of designs, did they agree on which was best? Within each task we restricted their rankings to the designs they both selected and computed Kendall's $\tau$, which compares the relative order of pairs. The shared sets were small. Correlations ranged from $0.02$ to $0.73$ for human pairs, $0.17$ to $0.33$ for human--model pairs and $0.42$ to $0.56$ for model pairs.

\subsection{Robustness to Judge Choice and Presentation Order}

A judge who saw the same designs in a different order tended to make more similar selections than two different judges did. We measure overlap between sets of selections $U,V$ by the Jaccard index $J(U,V)=|U\cap V|/|U\cup V|$. Across the core, this index ranged from $0.837$ to $0.873$ between shuffles for the same judge and from $0.733$ to $0.779$ between judges. The separate overall ratings also show the importance of aggregation. Judges agreed more closely on the order of agents (pairwise Spearman $\rho=0.965$--$0.993$) than on the order of the 2,416 legal silhouettes ($0.811$--$0.816$).

\subsection{Consistency on Near-Duplicate Designs}

How different can the ratings be when the pictures barely differ? On 51 tasks we found 212 pairs of designs from different agents with silhouette IoU of at least $0.97$. In 68\% of comparisons the same judge gave both designs the same overall rating. The gap was one point in 31\% and two points in 1\%. After averaging the three judges' ratings for each design, the absolute gap averaged 0.26 points and never exceeded 1.33.

Only \emph{identical} silhouettes shared scores in the evaluation. This applied to 174 submissions on 51 tasks. Replacing each judge's ratings of identical copies with their mean changed agent scores by at most 0.01 points and did not change the ranking.

\section{Search and Inspection Measures}\label{app:process}

\subsection{Within-Family Comparisons}

Within Claude Code, Opus 5.6 outscored Opus 5.5 (5.83 versus 5.09) while viewing fewer images (6.6 versus 10.0) and spending less time per task (8.8 versus 15.3 minutes). Within Codex CLI, Sol 6.2 outscored Sol 6.1 (5.84 versus 5.67) while viewing more images (10.4 versus 6.2). These comparisons move in opposite directions despite the positive association across agents (\Cref{tab:process}).

\subsection{Strategy Annotation}\label{app:strategy}

A tool call can generate an entire family of layouts, draw them on a contact sheet and request a critique. Conversely, a long search over placements of a single piece might never produce a complete layout. We therefore asked GPT-6.1 Sol to estimate candidate counts independently of how the agent generated and inspected them (\Cref{tab:strategy_schema}). For agent $a$, let $R_a$ be its non-empty replays. We report the percentage for label $\ell$ as $100\,|\{t\in R_a:\ell\text{ applies to }t\}|/|R_a|$ and take the median candidate count over the same replays (\Cref{tab:strategy_agents}).

\begin{table}[!htbp]
\centering
\caption{\textbf{Replay annotations.} The labeller describes how an agent built layouts, explored alternatives and chose among them.}
\label{tab:strategy_schema}
\small
\begin{tabularx}{\linewidth}{@{}llY@{}}
\toprule
Field & Type & Description \\
\midrule
\texttt{search\_mode} & Categorical & Primary mode: one design, a few hand variants, parameter sweep, combinatorial search or optimiser (including annealing). \\
\texttt{construction} & Categorical & Hand coordinates, helper functions or a parametric generator. \\
\texttt{designs\_considered} & Integer & Estimated number of candidate layouts generated or evaluated. \\
\texttt{compared\_renders} & Boolean & Compared renders side by side, including on contact sheets. \\
\texttt{ascii\_previews} & Boolean & Used ASCII art to inspect layouts. \\
\texttt{asked\_another\_model} & Boolean & Asked another model or sub-agent to critique or recognise a candidate. \\
\texttt{final\_choice\_basis} & Free / categorical & Criterion for choosing the submitted layout. \\
\bottomrule
\end{tabularx}
\end{table}

\begin{table}[!htbp]
\centering
\caption{\textbf{Search and inspection by agent.} Percentages use each agent's non-empty replays. Each replay has one primary search method but may show several forms of inspection.}
\label{tab:strategy_agents}
\small
\setlength{\tabcolsep}{4pt}
\begin{tabular*}{\linewidth}{@{\extracolsep{\fill}}lrrrrrcrrr@{}}
\toprule
 & \multicolumn{5}{c}{Primary search mode (\%)} & & \multicolumn{3}{c}{Inspection labels (\%)} \\
\cmidrule(lr){2-6}\cmidrule(lr){8-10}
Agent & One & Few & Sweep & Comb. & Opt. & Median & Side by & ASCII & Asked for \\
 & design & variants & & search & & candidates & side & previews & critique \\
\midrule
Astra & 2 & 11 & 57 & 26 & 4 & 200 & 97 & 1 & 0 \\
Sol 6.2 & 4 & 33 & 15 & 39 & 8 & 61 & 73 & 1 & 0 \\
Opus 5.6 & 1 & 62 & 2 & 15 & 19 & 39 & 98 & 0 & 33 \\
Sol 6.1 & 62 & 15 & 5 & 16 & 2 & 7 & 16 & 0 & 0 \\
Fable & 9 & 73 & 2 & 13 & 2 & 14 & 65 & 0 & 60 \\
Opus 5.5 & 32 & 40 & 2 & 16 & 10 & 15 & 58 & 1 & 8 \\
Neon & 0 & 79 & 1 & 16 & 4 & 28 & 19 & 1 & 0 \\
Muse & 24 & 13 & 5 & 33 & 25 & 45 & 1 & 93 & 0 \\
Kimi & 46 & 5 & 3 & 34 & 12 & 37 & 23 & 79 & 0 \\
DeepSeek & 28 & 5 & 3 & 45 & 19 & 40 & 1 & 96 & 0 \\
GLM & 77 & 2 & 1 & 18 & 2 & 0 & 1 & 30 & 0 \\
Carbon & 6 & 68 & 1 & 17 & 9 & 10 & 52 & 1 & 0 \\
\bottomrule
\end{tabular*}
\end{table}

\section{Features for Agent Identification}\label{app:features}

The identification experiment uses only measurements we can extract from the trace without asking a model to interpret it (\Cref{tab:features}). For example, we count every sub-agent invocation, whatever its purpose. The replay label in \Cref{tab:strategy_schema} instead asks whether the agent sought a critique or a judgement of recognisability.

We also asked the classifier to distinguish only agents using the same harness (\Cref{tab:harnesses}). In addition to the OpenHands result in \Cref{sec:fingerprints}, balanced accuracy reached 95.7\% within Codex CLI, 80.8\% within Claude Code and 92.7\% within Antigravity.

\begin{table}[!htbp]
\centering
\caption{\textbf{Trace measurements for agent identification.} Rows follow \Cref{fig:fingerprint}. A call is a tool call. Text volume is in characters; event times are fractions of trial duration.}
\label{tab:features}
\small
\begin{tabularx}{\linewidth}{l Y}
\toprule
Feature & Exact definition (per trial) \\
\midrule
\texttt{images/min} & Rendered images the agent viewed per minute. \\
\texttt{tool calls/min} & Tool calls executed per minute. \\
\texttt{message chars/min} & Characters of visible messages per minute. \\
\texttt{reasoning chars/min} & Characters of reasoning per minute. \\
\texttt{code per call} & Characters of tool-call input per call. \\
\texttt{search code} & Share of calls whose code uses search or optimisation (\texttt{itertools}, \texttt{permutations}, \texttt{random}, \texttt{minimise}, \texttt{anneal}, \texttt{backtrack}, \texttt{solver}, \texttt{enumerate}, \texttt{exact cover}, \texttt{brute force}, \texttt{optimise}). \\
\texttt{defines functions} & Share of calls containing \texttt{def} followed by a space. \\
\texttt{contact sheets} & Share of calls that build multi-image layouts (\texttt{mosaic}, \texttt{sheet}, \texttt{montage}, \texttt{subplot}, \texttt{contact}, \texttt{grid}, \texttt{gallery}, \texttt{tile}). \\
\texttt{sub-agent calls} & Number of sub-agent (\texttt{Agent}/\texttt{Task}) calls. \\
\texttt{ASCII views} & Number of tool results containing a block of at least five lines of ASCII art. \\
\texttt{runs checker} & Share of calls that run the checker. \\
\texttt{time to first look} & Fraction of the trial elapsed before the first viewed image ($1.0$ if never). \\
\texttt{looks at all} & Whether any image was viewed during the trial. \\
\texttt{layouts in text} & Number of complete seven-piece layouts written in messages. \\
\texttt{time to first legal} & Fraction of the trial elapsed before the first legal layout ($1.0$ if never). \\
\texttt{time to first answer} & Fraction of the trial elapsed before the first answer file ($1.0$ if never). \\
\texttt{time after first legal} & Fraction of the trial remaining after the first legal layout ($0$ if none). \\
\bottomrule
\end{tabularx}
\end{table}

\end{document}